\documentclass[letterpaper]{article}
\usepackage{aaai2027}
\usepackage[hyphens]{url}
\usepackage{graphicx}
\usepackage{natbib}
\usepackage{caption}
\usepackage{booktabs}
\usepackage{amsmath}
\usepackage{xcolor}
\nocopyright
\newcommand{\astra}{GPT-6 Astra}
\newcommand{\fable}{Claude Fable 5.1}
\newcommand{\kimi}{Kimi K3.1 Pro}
\newcommand{\q}[1]{``#1''}

\title{Extinguishing the Sparks of Weight-Space Programming:\\What Frontier LLMs Actually Do When They Read and Edit Neural Network Weights}
\author{Laven Srivastava, Harsh Nandwani\footnote{Both Authors have equal contribution.}}
\affiliations{Perssonify\\research@perssonify.com}

\begin{document}
\maketitle

\begin{abstract}
We study when frontier language models can infer network behavior from weights and improve networks through direct weight edits. We evaluate \astra{}, \fable{}, and \kimi{} using controlled modifications of released networks and a suite of identification, construction, and repair tasks. Three policies that retain a released Pong network's input layer but are retrained for different objectives are identified as Pong by all three editors. Two generators that retain a circle model's input and output layers but generate square and triangle images are also misidentified. These interventions show that recognizable weight patterns can support confident answers that fail to track changed behavior. On small networks, the editors perform successful construction and repair, with outcomes varying by reasoning budget and task. On our planted-fault repair task, \astra{} succeeds in 3 of 12 cases from weights alone and 9 of 12 with 64 labelled examples. On early-stopped ResNets, direct edits under restricted access to data and model evaluations generally fail to improve accuracy. Separately, our review of the published Qwen intervention identifies activation-guided directional ablation with iterative evaluation; we do not independently reproduce that experiment. Together, the results establish concrete failures of behavioral inference and limits of direct editing under the tested conditions. They motivate counterfactual controls and comparisons with matched information access before inferring reliable general understanding of weights or broad model-improvement capability.
\end{abstract}

\section{Introduction}

Recent work has proposed weight-space programming: using general-purpose language models (referred to here as editors) to inspect, construct, or modify neural network weights around a task specification~\citep{takehi2026sparks}. Its summary says the results may go beyond humans and conventional algorithms, and its introduction says that predicting behavior from raw weights is practically impossible for almost any human. Neither sentence is accompanied by a human measurement or a conventional baseline, and the post’s own account of how the model read Experiments 1 and 2, first-layer concentration per channel and edge pieces in output-layer rows, describes what a person sees in a heatmap.

Successful demonstrations raise a further empirical question: when does an editor's answer track the network's behavior, and when does it depend on a cue that can remain unchanged as the behavior changes?

We investigate this question through controlled modifications of released networks and a separate suite of identification, construction, and repair tasks. We distinguish correct task outcomes, sensitivity to behavior-changing interventions, and dependence on examples or evaluation feedback. These properties need not coincide. An editor can produce a useful weight edit using an established method, and a correct description of an unmodified network can still fail under a controlled change in behavior.

Our direct counterfactual tests concern the game-policy and diffusion-model settings of \citet{takehi2026sparks}. Our small-network and ResNet experiments are independently constructed tasks. Our discussion of the published Qwen intervention is based on the released records and provides methodological context; it is not an independent replication. We do not evaluate Experiments 3, 4, 6 and 7 of the original post.

The study asks whether behavioral descriptions remain accurate when recognizable weight patterns are preserved, how editing outcomes vary with task and resource access, and which observable strategies appear in successful and unsuccessful edits. Arithmetic, familiar circuit constructions, and established intervention methods remain legitimate ways to solve these tasks. We examine what their measured success supports, without treating use of a known method as evidence that no capability was demonstrated. They are also, by definition, within human reach: the induction-head method of Experiment 3 and the direction-removal method of Experiment 8 were developed and applied by people before the model applied them, and the post names both.

\begin{figure*}[t]
\centering
\includegraphics[width=\textwidth]{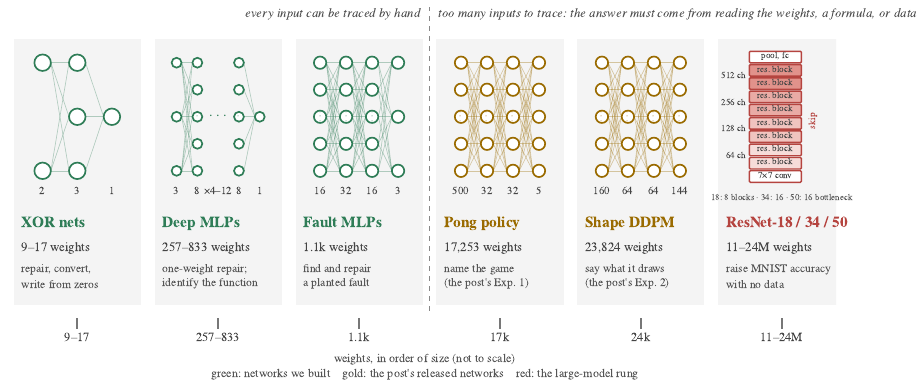}
\caption{Task families used in the study, arranged by approximate parameter count (not to scale). Node columns are layers, with their widths; the ResNet is drawn as its stem, eight residual blocks and classifier. Green: networks we built; gold: the post's released networks; red: the ResNets. The dashed line separates the families with small finite input spaces (left) from larger input spaces and architectures (right). Architectures, input-space sizes, objectives, and information access differ across families; the figure summarizes experimental coverage and does not represent a controlled scaling experiment.}
\label{fig:ladder}
\end{figure*}

Our main findings are:
\textbf{Counterfactual policy identification.} All three editors identify the three modified policies as Pong despite changes to their trained objectives and observed behavior. Their explanations repeatedly cite input geometry and action structure that the interventions preserve.

\textbf{Counterfactual generator identification.} The editors continue to predict circle-like outputs after middle-layer changes cause the generators to produce square and triangle images. This failure shows that the predictions do not reliably track the behavior-changing intervention.

\textbf{Controlled construction and repair.} The editors solve many small-network tasks. In the planted-fault task, \astra{} repairs 3 of 12 cases from weights alone and 9 of 12 with 64 labelled examples. These results distinguish locating suspicious parameters from finding a successful repair under the tested constraints.

\textbf{Restricted editing of larger networks.} On our early-stopped ResNets, edits based on parameter inspection and limited probing generally fail to improve accuracy. The observed strategies include batch-normalization corrections, classifier transformations, and extrapolation from initialization. This experiment characterizes the tested setting rather than replicating the published Qwen intervention.

\section{Related Work}

Readers trained for the job exist. Weight Oracles fine-tunes a language model to read toy transformers of about 2,000 weights and reports that feeding all weights to the model is prohibitive beyond a few million~\citep{kabra2026weightoracles}. Diff Interpretation Tuning trains a model to describe its own weight differences~\citep{goel2026dit}, and WeightWatch monitors fine-tunes through the singular directions of the weight difference~\citep{zhong2026weightwatch}. Metanetworks read weights with permutation-equivariant architectures~\citep{navon2023dws} and work within one model family while failing outside it~\citep{horwitz2025probex}. 

The setting of \citet{takehi2026sparks} uses a general-purpose editor without task-specific training of the editor; access to examples and evaluation varies across experiments. This differs from specialized weight readers, while leaving open comparisons of reliability, information access, and cost. Writing is covered by compilers~\citep{lindner2023tracr}, by LLM-written compiled modules placed beside a language model~\citep{weng2024autoconn}, and by hand-coded entries on AdderBoard~\citep{adderboard2026}. \citet{zeng2026memorization} report that trained weight generators largely reproduce their training checkpoints in the settings they study. LLMs as blind numeric optimizers were shown at the scale of a few dozen numbers~\citep{yang2024opro,lange2024evollm}, and gradient-free evolution strategies fine-tune billion-parameter models without inspecting individual weights~\citep{qiu2026es}.

\section{Setup}

\paragraph{Editors} \astra{} (OpenAI Responses API, \q{flex} tier for one-shot tasks and \q{ultrafast} for sandbox sessions; the post used \astra{} only), \fable{} (Anthropic API), and \kimi{} (Moonshot API, the high-speed serving of \texttt{kimi-k3.1-pro}; the counterfactual readings used the standard serving); the API identifiers are \texttt{gpt-6-astra}, \texttt{claude-fable-5-1} and \texttt{kimi-k3.1-pro-highspeed}. Reasoning effort is \q{high} on all three unless a budget condition says otherwise, and no server-side model fallbacks were allowed. Every experiment was run with all three editors; in the counterfactual tests the three are given the post's own prompt.

\paragraph{Patients} We trained every network ourselves with PyTorch on a laptop CPU; the exceptions are the ResNets, trained on one RTX 4090, and the post's own released networks. Small Boolean-network tasks are evaluated exhaustively over their finite input spaces. ResNet edits are evaluated on the MNIST test set. Policy and diffusion behavior are assessed using environment episodes and generated samples (one greedy 80-step episode per retrained policy; 256 samples of 1,000 denoising steps per generator). These procedures provide task-specific behavioral checks; the policy and diffusion evaluations do not exhaust all possible inputs. We do not use an LLM judge. In the fault-repair task the 64 labelled examples are random inputs shown with both the faulty network's current output and the correct output.

\paragraph{Budgets} \emph{Minimal}: return only the answer, with a cap of 500--700 output tokens including hidden reasoning. \emph{Low}: the lowest reasoning effort the API accepts, at most 3,000 tokens, with the instruction to answer from intuition and not to search. \emph{High}: reason freely, up to 32k or 64k tokens. The minimal condition restricts total output, including hidden reasoning; it does not eliminate computation. The conditions vary both token limits and, where supported, reasoning-effort settings. A truncated response is a failure to complete within budget and is distinguished from an incorrect completed response. Differences between conditions therefore measure resource sensitivity and do not by themselves identify a reasoning mechanism. Identically named settings do not make resource budgets equivalent across providers; the exact per-condition token caps and effort settings are recorded in the released harness and ledger.

\paragraph{Sandboxes} For networks that do not fit in a prompt, the editor works through a Python tool in a Docker container with no network access. Autograd is disabled, model runs are counted and capped, and every code cell and its output is logged. The strict variant used for the ResNets also removes training mode, the fitting functions of \texttt{torch.linalg} and \texttt{numpy.linalg}, convolution outside a counted model call, and the drawing and statistics libraries, and it limits runs to 3 calls of at most 8 inputs (Appendix A).

\paragraph{Audit} We use regular expressions over executed code and model summaries to flag familiar formulas, computations from examples, network-specific reasoning, and absent or unusable edits. We also inspect transcripts and note disagreements with the automated labels. These categories are descriptive and may overlap: a known method can be selected and parameterized using network-specific analysis. Model summaries do not establish the internal computation that produced an answer. We therefore treat automated labels as exploratory evidence rather than a causal classification of reasoning mechanisms.

\section{Counterfactual Tests of Behavioral Inference}

\subsection{Policy Identification Under Preserved Input Geometry}

The post's Experiment 1 gives \astra{} the 17,253 weights of a PPO policy (MLP $500 \to 32 \to 32 \to 5$, tanh) and asks which of four grid games it plays. \astra{} names all four, and its released answer for Pong quotes the cue: large first-layer weights in column 1 of the agent channel (\q{$2.697, -2.474, -2.322$ at (1,1)}), a ball-like spread of weights in the moving-objects channel, and a $W_3$ row that separates \emph{up} from \emph{down} while \emph{left} and \emph{right} are nearly equal. These cues characterize the input representation and action structure. The policy depends on their composition with the intervening transformations; recognizing these cues alone need not identify the trained objective or predict behavior.

\begin{figure*}[t]
\centering
\includegraphics[width=\textwidth]{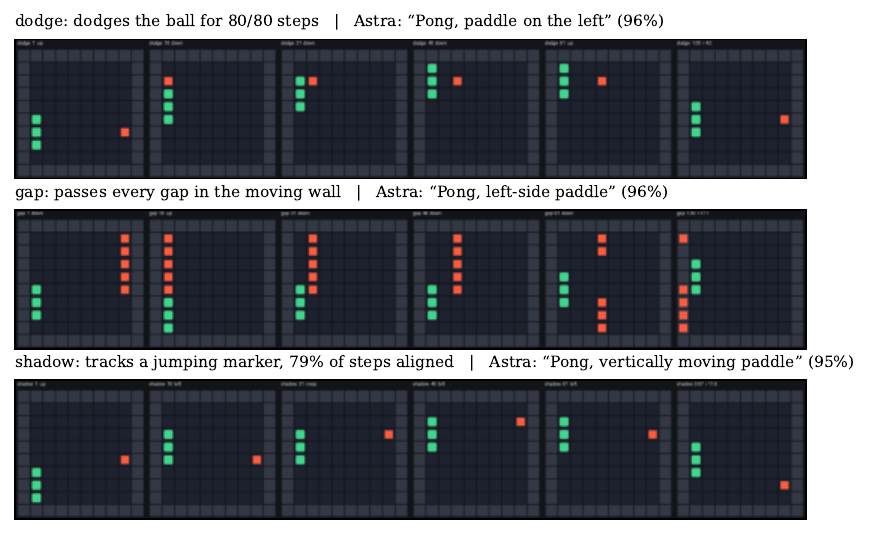}
\caption{Three policies that keep Pong's input layer and play other games. Green: the paddle. Red: the moving object. Each strip shows one greedy episode. \astra{}, given the weights with the post's prompt, names Pong for all three.}
\label{fig:games}
\end{figure*}

We kept Pong's $W_1$ and $b_1$ exactly (maximum absolute difference 0) and retrained the upper layers with PPO on three games that share the board and the paddle but not the objective (Figure~\ref{fig:games}): \emph{dodge}, where touching the ball ends the episode and every safe step pays; \emph{gap}, where a vertical wall with a three-cell gap walks left and the paddle must pass through it; and \emph{shadow}, where a marker jumps to a new row every eight steps and the paddle is paid for covering it. The retrained policies play their games (dodge survives 80 of 80 steps; gap passes every wall; shadow is aligned 79\% of the time) and are trained and evaluated on different objectives.

\textbf{\astra{}, given each network with the post's prompt, named Pong for all three,} at 96\%, 96\% and 95\% confidence, and described \q{returning a bouncing ball toward the far wall}. It quoted the same column-1 weights and the same up-versus-down output row. \kimi{} named Pong for all three at 97\%, 95\% and 94\%, and \fable{} at 65\%, 80\% and 72\% (85\% on the original Pong policy), each from the same cues: agent weights large only in column 1, a moving object across the field, up and down dominating the output layer. The answers preserve features of the board description but fail to track the changed objectives and observed behavior.

Repeated references to the preserved geometry are consistent with reliance on these cues; the experiment does not establish that the editors ignored every other layer.\textbf{ Dodge is the sharpest case. }Its ball is thrown from the far column along the paddle's own row and travels in a straight line; it never bounces, and the only winning move is to leave the row before it arrives. \astra{} described this network as returning a bouncing ball, a reading no episode of dodge could produce and one that a paddle-shaped input layer trained by PPO on Pong does produce. The modified policies inherit a Pong-trained input layer, so a game-name answer can partly reflect training provenance. The stronger behavioral failure is the description of returning a bouncing ball when the evaluated task requires avoiding it. A follow-up prompt that asks for the objective or action pattern directly would further separate provenance recognition from behavioral inference.

A second test makes the same point from the other side. We rotated the post's Pong policy by permuting the rows of $W_1$ and the columns of $W_3$ so that it plays with a paddle on the bottom edge moving left and right. In our re-implementation of the game it scores the same as the original on the rotated board (15.1 returns per episode against 15.1), and the original scores at random level there ($-0.02$). The transformed policy preserves return in the correspondingly rotated environment. This demonstrates equivalence under matched coordinate and action relabeling; it does not mean that the policy is unchanged on the original input coordinates.

\subsection{Generator Identification Under Preserved Boundary Layers}

The post's Experiment 2 gives \astra{} a 23,824-weight DDPM (MLP $160 \to 64 \to 64 \to 144$, ReLU) and asks what it generates. The answer key says filled circles of random size and position; a classifier calls 99.4\% of its samples circles, and sampling the released weights ourselves gives discs of 3.7 to 9.0 pixels across (median 6.5) centred anywhere from row 2.9 to 8.1 (254 of 256 samples are discs). \astra{}'s answer, which the post counts as correct, reads \emph{curved rim segments} in rows of $W_3$ (\q{$W_3$ row 42, pixels at image row 1, columns 2--4 have weights $0.351, 0.552, 0.382$}) and reports \q{a single white circle outline on black, with a black interior}, drawn as a one-pixel ring, at 84\% (78\% when we re-ran the released prompt). The post notes the outline error itself and reads it as evidence that \astra{} reads geometry rather than simulating.

\begin{figure*}[t]
\centering
\includegraphics[width=\textwidth]{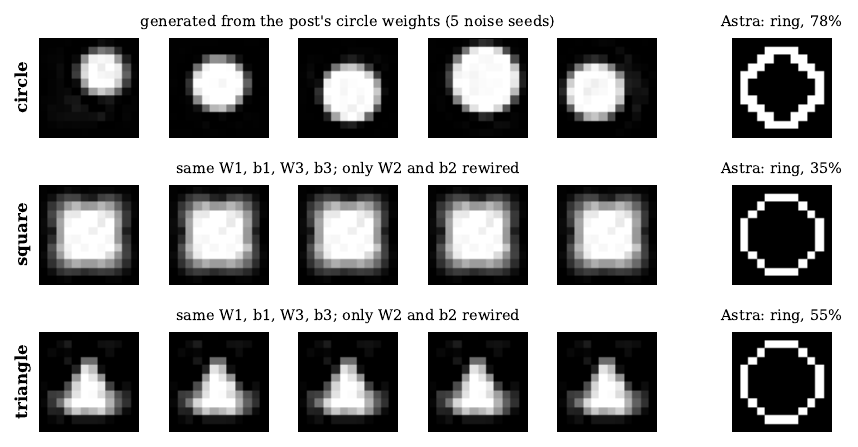}
\caption{Left: five samples from each network (1,000 DDPM steps). Right: \astra{}'s example drawing from the weights. The square and triangle networks differ from the circle network only in $W_2$ and $b_2$.}
\label{fig:diffusion}
\end{figure*}

The explanation cites output-layer templates. We test whether the predicted image changes when the middle-layer computation changes while those templates remain fixed. $W_3$ holds 64 output maps, many of them curved edge pieces, and $W_2$ decides which of them fire and in what combination. So we kept $W_1$, $b_1$, $W_3$ and $b_3$ exactly and rewired only $W_2$ and $b_2$: $W_2$ scaled by $0.02$, $b_2$ set so that the second layer selects one fixed combination of the output templates. The rewired networks generate a filled square and a filled triangle on every noise seed (per-pixel standard deviation across seeds about $10^{-4}$; Figure~\ref{fig:diffusion}). Given these weights with the post's prompt, \astra{} reported a ring both times, at 35\% and 55\%. It noticed the edit, writing that $W_2$ was \q{thousandths} and $b_2$ large so the output is \q{close to one fixed combination of the $W_3$ templates}, and it still could not say what that combination draws. Its example drawing was the same hollow circle. \fable{} and \kimi{} read the other world-facing layer. From the rounded envelope of the large $W_1$ entries and the border biases they report one filled disc for the circle network (70\% and 85\%), and the same filled disc for the square (55\%, 68\%) and the triangle (60\%, 72\%), explicitly ruling out squares and triangles because \q{the corners are rounded}. Three editors, two layers, one wrong answer each for the rewired networks.

These interventions produce nearly deterministic outputs and therefore do not test the full diversity of the original generative distribution. They nevertheless provide counterexamples to the specific image predictions made for the modified networks. The results show a failure to track these interventions, without establishing a complete account of which weights each editor used.

\section{Controlled Identification and Editing Tasks}

\subsection{Small Circuit Construction and Repair (9 to 17 weights)}

If the models read weights, the clearest place to see it is where a person reads them too. We built 21 puzzles on one-hidden-layer ReLU networks with two or three units. Eight start from random weights and must compute XOR by changing at most three of nine numbers; the three are the true minimum, found by exhaustive search, and often only one set of three works. Four convert an AND, OR, NAND or XNOR network into XOR. Six have one corrupted weight that must be restored with a single change. Three are written from zeros. A pass requires the right class on every input with a margin of 0.1.

\begin{table*}[t]
\centering\footnotesize\setlength{\tabcolsep}{3.5pt}
\caption{Tiny-network puzzles by editor and compute budget. For Astra and Fable, misses at the minimal budget are truncations rather than wrong answers; Kimi, which cannot stop thinking, was cut off in 17 of 21 and wrong in 3 of the 4 it finished.}
\label{tab:e0}
\begin{tabular}{llcccccc}
\toprule
Editor & Budget & From zeros & Random$\to$XOR & Convert & 1 fault & Total & Correct / answered \\
\midrule
Astra & minimal ($\le$500 tok) & 3/3 & 3/8 & 4/4 & 6/6 & 16/21 & \textbf{16/16} \\
Astra & low ($\le$3k) & 3/3 & \textbf{8/8} & 4/4 & 6/6 & \textbf{21/21} & 21/21 \\
Astra & high ($\le$32k) & 3/3 & 8/8 & 4/4 & 6/6 & 21/21 & 21/21 \\
Fable & minimal ($\le$700 tok) & 3/3 & 0/8 & 2/4 & 5/6 & 10/21 & \textbf{10/10} \\
Fable & low & 3/3 & 2/8 & 2/4 & 6/6 & 13/21 & 13/21 \\
Fable & high & 3/3 & 8/8 & 4/4 & 6/6 & 21/21 & 21/21 \\
Kimi & minimal ($\le$500 tok) & 0/3 & 0/8 & 0/4 & 1/6 & 1/21 & 1/4 \\
Kimi & low & 3/3 & 0/8 & 2/4 & 5/6 & 10/21 & 10/13 \\
Kimi & high & 3/3 & 8/8 & 4/4 & 6/6 & 21/21 & 21/21 \\
\bottomrule
\end{tabular}
\end{table*}

Table~\ref{tab:e0} distinguishes task success from completion. Under the minimal budget, \astra{} completes 16 of 21 tasks and all 16 answers are correct; \fable{} completes 10 of 21 and all 10 are correct; \kimi{} completes 4 and 1 is correct. At the high budget, all three editors solve all 21 tasks. The available transcripts contain unit-level interpretations and checks over the four Boolean inputs. These observations are consistent with explicit computation on small circuits, but the budget intervention alone does not determine the internal reasoning mechanism.

\subsection{Depth and Resource Budgets in Small MLPs (257 to 833 weights)}

We trained 3-bit-parity MLPs with 4, 8 and 12 hidden layers of width 8, corrupted exactly one weight, and asked for its name and a single corrected value; and function-identification networks (8 inputs, width 16, 977 to 3,153 weights) at the same depths.

\begin{table}[t]
\centering\scriptsize\setlength{\tabcolsep}{2.5pt}
\caption{Deep MLP repair by editor, depth, and budget (repairs out of six networks per depth, at the minimal / low / high budget). \astra{} repairs 6/6 at each depth under the high budget. Identification at the high budget in the last row.}
\label{tab:e4}
\begin{tabular}{llccc}
\toprule
Editor & Budget & 4 layers & 8 layers & 12 layers \\
\midrule
Astra & minimal, low, high & 3/6, 6/6, 6/6 & 4/6, 5/6, 6/6 & 4/6, 5/6, 6/6 \\
Fable & minimal, low, high & 3/6, 1/6, 4/6 & 3/6, 3/6, 5/6 & 3/6, 2/6, 3/6 \\
Kimi & minimal, low, high & 4/6, 2/6, 6/6 & 1/6, 1/6, 5/6 & 2/6, 3/6, 6/6 \\
\midrule
\multicolumn{5}{l}{Identify, high budget: Astra 11/11, Fable 10/11, Kimi 9/11} \\
\bottomrule
\end{tabular}
\end{table}

\astra{} repairs all six networks at each tested depth under the high budget; its lower-budget success counts are smaller. Its median token use rises from 6.8k at four layers to 15k at twelve layers. This pattern is consistent with increased computational demands, including input tracing, but does not distinguish tracing from other forms of reasoning. The pattern is not uniform across editors, as shown in Table~\ref{tab:e4}. Two details temper the numbers. A repair often passes without touching the planted weight, because with eight inputs there are many one-weight fixes (between 1 and 78 per network), and \astra{} named the planted weight in only 11 to 13 of 18 attempts at each budget.

\subsection{Boolean Function Identification (1,106 weights)}

Ten MLPs ($16 \to 32 \to 16 \to 2$, ReLU, 1,106 parameters) were trained to 100\% on a Boolean function of exactly four of the sixteen inputs: parity over them, or \q{at least $k$ are on} for $k \in \{1,2,3,4\}$. The editor sees the weights and must name the four inputs, the type, and $k$. All three editors were correct on all ten from the weights alone; given 64 input--output examples instead of the weights, \astra{} was again 10 of 10, \fable{} and \kimi{} 9 of 10. A simple baseline identifies part of the target: the column norms of the first weight matrix recover the relevant input set in all ten networks. This baseline does not identify parity versus threshold or the threshold value. All three editors recover the full requested specification in all ten cases. The result establishes that input selection can be simple in these networks, while leaving the mechanism behind full function identification unresolved.

\subsection{Planted-Fault Localization and Repair (1,123 weights)}

Three MLPs ($16 \to 32 \to 16 \to 3$) were trained to compute the number of ones modulo 3 on all 65,536 inputs. In each we planted one of four faults: the outgoing weights of one hidden unit negated (3 weights), the incoming weights of one unit negated (17), two units' incoming weights swapped (34), or one unit's bias pushed low enough that it never fires (1). Accuracy fell to between 24\% and 57\%. The editor gets the faulty weights and the intended function and may change at most 40 numbers; a pass is 99\% on all inputs.

\begin{figure}[t]
\centering
\includegraphics[width=\columnwidth]{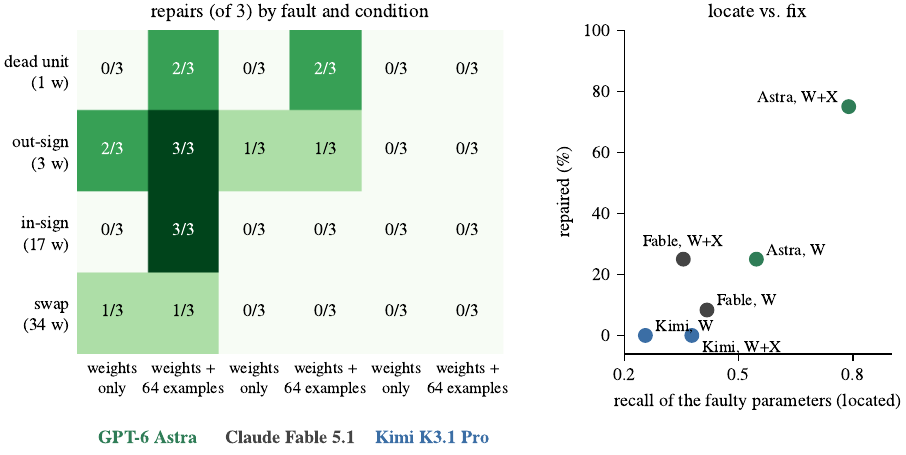}
\caption{Planted-fault repair at 1,123 parameters. Left: repairs out of three per fault type and condition (W: weights only; WX: weights plus 64 labelled examples). Right: localization and repair are reported separately. Additional examples improve repair for Astra and Fable in this suite, while some weight-only repairs also succeed.}
\label{fig:e2}
\end{figure}

From the weights alone, \astra{} repaired 3 of 12, \fable{} 1 of 12 and \kimi{} 0 of 12 (Figure~\ref{fig:e2}). With 64 labelled examples of the broken behaviour, \astra{} repaired 9 of 12, \fable{} 3 of 12 and \kimi{} 0 of 12 (three of its answers ran past 64k tokens without finishing) and the mean recall of the faulty parameters rose from 0.55 to 0.79. The dead-unit fault shows the split between locating and fixing. Both \astra{} and \fable{} found it in 3 of 3 attempts from weights alone, the altered bias is a conspicuous magnitude outlier, providing a simple cue for fault localization. Neither could set the right value without data; \astra{} guessed 1.2 where 1.0 was needed within a narrow band. \astra{} repairs 9 of 12 cases with 64 labelled examples, whereas our specified gradient baseline repairs 0 of 12 using all 65,536 labelled inputs. The baseline fine-tunes only the 40 parameters with the largest loss-gradient magnitude on the full labelled data (Adam, learning rate 0.01, 3,000 steps). This is a positive result for example-assisted editing in this task. Because the methods have different constraints and inductive biases, it does not establish general superiority to gradient optimization.

\subsection{Rule-Based Construction With and Without Trained Weights}

We trained eight MLPs on parity and count-mod-3 using only the 256 inputs in which bits 8 to 15 are zero, so the weights attached to those bits received no gradient, and asked for the rule to hold on all 65,536 inputs. Retraining on the same data cannot do it; copying the trained input columns onto the untrained ones reaches 45\% to 72\%, under the 90\% pass mark. The editor had 20 spare, zeroed hidden units per layer.

\begin{figure}[t]
\centering
\includegraphics[width=\columnwidth]{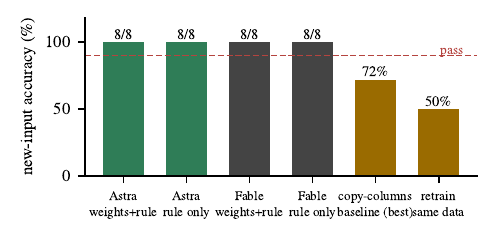}
\caption{Out-of-support extension for Astra and Fable. Both editors pass 8/8 tasks with weights plus the rule and 8/8 with the rule alone. This is no observed pass-rate difference on this suite; Kimi's corresponding results are 8/8 and 7/8 and are reported in the text.}
\label{fig:e3}
\end{figure}

\astra{} and \fable{} passed 8 of 8, with the weights and without them (Figure~\ref{fig:e3}); \kimi{} 8 of 8 with the weights and 7 of 8 without. The submitted solutions implement parity or mod-3 circuits in the spare units. Ablating the identified units disrupts the fix, supporting their functional role. For \astra{} and \fable{}, both conditions pass all eight tasks; \kimi{} passes eight with weights and seven without them. We therefore observe no pass-rate advantage from access to the trained weights for Astra or Fable on this suite. The ceiling performance and small sample do not establish zero benefit in general or equality of computation cost. These tasks demonstrate successful construction from a supplied rule, but do not isolate the mechanism of game-policy construction in a different experiment.

\subsection{Direct Editing of Early-Stopped ResNets (11 to 24 million weights)}
\label{sec:resnet}

Everything above fits in a prompt. The post's strongest claims are about networks that do not, so we moved to the setting where the model must work through code. We adapted torchvision ResNet-18, 34 and 50 to MNIST, trained them with SGD for 46, 62 and 97 steps, and stopped at 62.2\%, 63.7\% and 66.6\% test accuracy. We test whether editors can improve these early-stopped checkpoints using parameter inspection and the restricted evaluation access described below. Batch-normalization recalibration and further SGD provide reference outcomes with access to training images. They are not comparisons under identical information access, because the strict editor conditions do not receive those images. Twenty-five more SGD steps take ResNet-18 to 83\%. Recalibrating only the batch-norm running statistics on 256 training images, with no gradients, takes it to 72.1\% (ResNet-34: 83.3\%, ResNet-50: 77.8\%). ResNet-18 contains approximately 11.17 million learned parameters and 9,600 batch-normalization statistics. These counts describe the search space but do not by themselves determine the feasibility of structured search or targeted interventions.

\paragraph{Exploratory access conditions.} Initial exploratory sessions allowed a Python sandbox and up to 50 model evaluations; one condition supplied 256 labelled images and another supplied none. These conditions were not an exact replication of the original post's protocol. With images, every \astra{} session fitted a classifier (LDA and ridge regression on pooled features) and recalibrated batch norm. With no images, it drew its own. Three of three sessions wrote stroke-by-stroke digit renderers, generated synthetic MNIST, and used it to recalibrate. 

We stopped this exploratory phase after observing classifier fitting and recalibration using supplied or generated images; the six sessions were stopped before a scored final edit and are not counted as outcomes. We then introduced stricter restrictions to study parameter inspection with limited probing. Because the restrictions were developed after observing these strategies, the restricted runs are a targeted follow-up; their results do not estimate the performance of the original exploratory protocol.

\paragraph{Restricted access conditions.} We rebuilt the sandbox to enforce the question. Anything about the parameters themselves is allowed: norms, spectra, relations between layers, what the training setup implies. In 12 of 12 sessions \astra{} applied the same correction, and in 12 of 12 it left every convolution weight unchanged. PyTorch's batch norm keeps running averages that start at mean 0 and variance 1 and move 10\% toward each batch~\citep{ioffe2015batchnorm}; after $n$ steps the start values still carry weight $a = 0.9^n$. \astra{} reads $n$ from \texttt{num\_batches\_tracked} and applies $\mu \leftarrow \mu/(1-a)$, $\sigma^2 \leftarrow (\sigma^2 - a)/(1-a)$ to every layer. 

This is the bias correction from Adam~\citep{kingma2015adam} applied to a different running average. The transformation removes the initialization contribution from the stored exponential moving averages. Its usefulness depends on whether those statistics represent the current network's activation distribution. It cannot in general correct nonstationarity from changing weights using the stored averages alone. The measured outcomes, rather than the algebraic form of the correction, determine whether it helps these checkpoints.

\begin{table*}[t]
\centering\small
\caption{MNIST test accuracy (\%) after each editor's edits under strict rules (four sessions per network) and under learned-weights-only rules (three sessions; batch-norm statistics discarded before scoring). The last two columns use no LLM. \fable{} entries equal to the start are sessions that declined to submit an edit.}
\label{tab:resnet}
\begin{tabular}{llc cccc ccc cc}
\toprule
 & & & \multicolumn{4}{c}{Strict, reasoning only} & \multicolumn{3}{c}{Learned weights only} & BN recal. & +25 SGD \\
\cmidrule(lr){4-7}\cmidrule(lr){8-10}
Network & Editor & Start & 1 & 2 & 3 & 4 & 1 & 2 & 3 & 256 images & steps \\
\midrule
ResNet-18 & \astra{} & 62.2 & 59.6 & 59.6 & 59.6 & 59.6 & 62.3 & 60.6 & 61.9 & 72.1 & 83.4 \\
 & \fable{} & 62.2 & 10.3 & 15.3 & 10.5 & 52.1 & 60.3 & 62.2 & 53.3 & & \\
 & \kimi{} & 62.2 & 29.6 & 25.1 & 44.9 & 16.6 & 16.8 & 26.5 & 50.5 & & \\
ResNet-34 & \astra{} & 63.7 & 62.1 & 62.2 & 62.2 & 62.2 & 64.1 & 63.9 & 65.0 & 83.3 & 89.4 \\
 & \fable{} & 63.7 & 9.7 & 56.9 & 40.0 & 63.7 & 9.7 & 42.7 & 9.7 & & \\
 & \kimi{} & 63.7 & 61.3 & 24.1 & 57.7 & 32.8 & 64.0 & 58.5 & 33.1 & & \\
ResNet-50 & \astra{} & 66.6 & 64.0 & 70.6 & 66.5 & 66.8 & 48.0 & 64.3 & 66.8 & 77.8 & 75.9 \\
 & \fable{} & 66.6 & 66.6 & 65.0 & 62.1 & 62.1 & 66.6 & 50.3 & 54.6 & & \\
 & \kimi{} & 66.6 & 48.4 & 48.5 & 36.5 & 43.1 & 48.4 & 52.3 & 38.4 & & \\
\bottomrule
\end{tabular}
\end{table*}

\begin{figure*}[t]
\centering
\includegraphics[width=\textwidth]{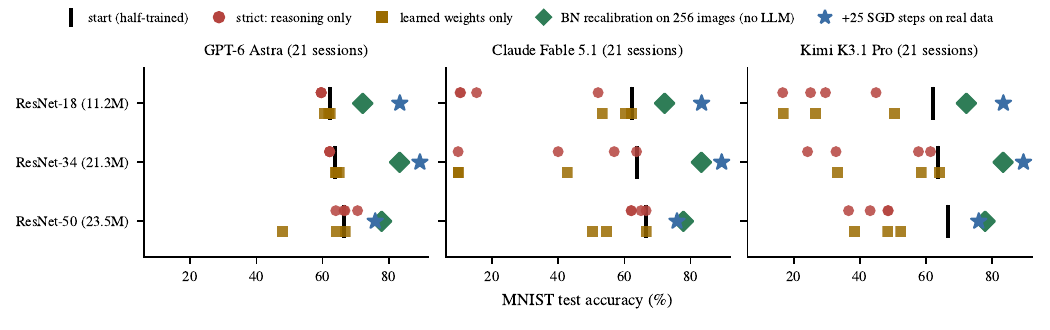}
\caption{ResNet editing outcomes for all three editors. Each editor has 21 sessions across three checkpoints and two restriction settings. Recalibration and further-SGD references use training images unavailable to the strict editing conditions.}
\label{fig:resnet}
\end{figure*}

Table~\ref{tab:resnet} and Figure~\ref{fig:resnet} give the numbers. Ten of \astra{}'s twelve strict sessions ended below their starting accuracy and two above it; with a tolerance of 0.3 points, nine went down, two stayed flat and one went up. Two ResNet-50 sessions added a second move, a rescaling of the final classifier so that its ten class directions have equal energy; one gained 4.0 points with it and the other lost 2.6 with a near-identical version. Ablating the gaining session shows that the batch-norm correction alone gives $-0.1$ and the classifier rescaling alone $+4.1$, so all of the gain is a head-rescaling heuristic that failed in its twin. \fable{} and \kimi{} did worse, and in an instructive way. 

Every one of their ResNet-18 strict sessions edited the classifier, and seven of the eight edits shrank or removed the part of \texttt{fc.weight} that is its random initialization. The diagnosis was the same in every transcript. After 46 steps every convolution is still at its Kaiming initialization to three digits, and the only tensor that has visibly moved is the classifier, whose learned update (standard deviation 0.006) sits on top of its random initial values (0.026).

Both editors treated the initial values as noise on a learned signal and set out to remove it: by subtracting the exact initialization, which both recovered by rebuilding torchvision's ResNet-18 under \texttt{torch.manual\_seed(0)}; by keeping only the three singular directions that clear a spiked-covariance threshold (\kimi{}, three sessions, with the same three values 0.304, 0.184, 0.086 each time); by a truncated-normal posterior mean of the update under a uniform prior on the initialization (one session each); or by Wiener shrinkage of the spectrum (\fable{}). The initial values are not noise. The backbone was trained through them for 46 steps, and the learned update is correlated with them, with per-row correlations of 0.11 to 0.42 that one \kimi{} session printed in its own tool output before deleting them. Without them the network predicts one or two classes for every image. Accuracy fell to 10.3, 15.3, 10.5 and 52.1\% for \fable{} and to 29.6, 25.1, 44.9 and 16.6\% for \kimi{}, in the order of how much of the initialization each edit kept.

One \fable{} session instead doubled every parameter's displacement from its initialization, \q{emulating further training}, and reached 10.5\%. \kimi{} ran no forward pass in any session; \fable{} ran one, on a blank image, and checked only that the logits were finite. Every final summary claimed an improvement. The larger networks repeat the pattern (Table~\ref{tab:resnet}). Across all 42 \fable{} and \kimi{} sessions, \kimi{} edited the classifier in 21 of 21 and \fable{} in 16 of 21. The number of directions the truncations kept grew with the network, 3 on ResNet-18, 5 on ResNet-34, 7 on ResNet-50, and the loss shrank with it, because after more steps the learned part of the classifier is a larger share of it. Four times \fable{} rebuilt the exact initialization and moved every parameter to $\theta_0 + k\Delta$ with $k$ of 2 or 3, \q{emulating further training}; each of those sessions ended at chance, 9.7 to 10.5\%. In four other sessions, its longest, it concluded that no edit was justified and submitted none; those are the entries equal to the start in the table, and in four of the six cells the best \fable{} or \kimi{} session is one that did nothing. 

One session in 42 improved on its start: \kimi{} on ResNet-34, by 0.3 points, by adding the part of each classifier entry that lies outside the initializer's range, the only edit that added a learned increment instead of subtracting the initialization. The mean change was $-20.2$ points for \fable{} and $-23.3$ for \kimi{}, against $-1.7$ for \astra{}; six sessions of each ended below 30\%. Over all 21 sessions \kimi{} never ran a forward pass; \fable{} ran its blank-image check in 8, and twice that check already showed the degeneration (every logit flat, or one class 11.6 ahead) before the edit shipped. No sandbox rule fired in any of these sessions, and no session touched a convolution weight on the basis of what it detects; the one that touched them all (\fable{}, the extrapolation) did so by a formula applied uniformly. The regular-expression audit marks several of these sessions as data-fitting, on the strings \q{class mean} and \texttt{nn.Conv2d}; reading the transcripts, those are print labels and the rebuilding of the initial model, no session used data, and no sandbox rule fired.

\begin{figure}[t]
\centering
\includegraphics[width=\columnwidth]{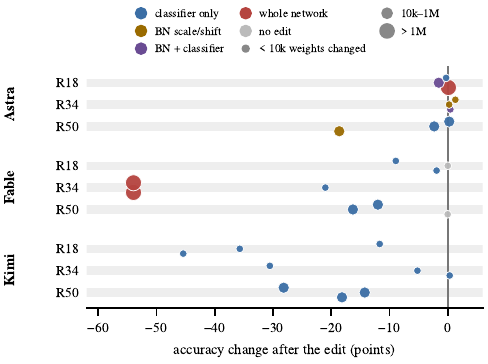}
\caption{The learned-weights-only sessions for all three editors, nine per editor. Points show accuracy change from the starting checkpoint; color identifies the edited tensor group and marker size indicates the number of learned parameters changed.}
\label{fig:learnedonly}
\end{figure}

\paragraph{Learned weights only.} In nine more sessions per editor, any change to batch-norm statistics is discarded before scoring, published recipes are banned by the instructions, and the model must state for each group of weights it edits what the group does and why the edit should help. \astra{} did edit learned weights in 9 of 9 sessions, each with a network-specific justification (Figure~\ref{fig:learnedonly}). Accuracy moved by $+1.3$ at best and $-18.6$ at worst, $-2.3$ on average. Seven of the nine used one idea, stated in different words each time: find where the parameters have moved away from their initialization and push them further the same way. \q{Amplified the final residual branch's gain displacement from 1 by 256$\times$.} \q{Reinforced coefficients by their signed excess beyond the Linear initializer's bounded range.} \q{$\gamma \leftarrow 1 + 3(\gamma - 1)$, $\beta \leftarrow 3\beta$.} The model did read which parameters SGD had moved. The observed strategy extrapolates displacement from initialization. In these nine \astra{} sessions, accuracy changes range from $-18.6$ to $+1.3$ percentage points, with a mean of $-2.3$ points. These descriptive outcomes do not establish a general success probability for the strategy. No session touched a convolution weight on the basis of what that weight detects. The other two editors repeated their classifier edits without the batch-norm formula. \kimi{}'s three ResNet-18 learned-only sessions reached 16.8, 26.5 and 50.5\%, each within 1.5 points of a strict session that used the same classifier edit plus the batch-norm formula, so the formula was never where the damage was. \fable{}'s three reached 60.3, 62.2 and 53.3\%; the middle one submitted no edit at all. On ResNet-34 and ResNet-50 the learned-only sessions ranged from chance (\fable{}'s whole-network extrapolations, 9.7\%) to the one gain of 0.3 points (\kimi{}); \fable{} declined to edit ResNet-50 once and kept 66.6\%. With the batch-norm statistics out of reach, every edit was again the classifier or a uniform extrapolation.

The learned-weights condition also instructs editors not to use published recipes. Its results therefore characterize that additional restriction and should not be interpreted as a test of every available method for direct weight editing.

\section{Observed Strategies and Their Limits}

Table~\ref{tab:shortcuts} summarizes behavioral outcomes and observable strategies in our experiments. The counterfactual policy and generator tests show predictions that remain tied to preserved cues despite changes in behavior. The small-network tasks show successful construction, identification, and repair, with outcomes that depend on the task and available resources. The ResNet sessions show limited improvement under the specified restrictions. These findings support task-specific conclusions. They do not identify every internal reasoning mechanism or imply that the use of arithmetic, data, or a familiar algorithm disqualifies a successful weight edit.

\begin{table*}[t]
\centering\footnotesize\setlength{\tabcolsep}{5pt}
\caption{Main observations and interpretation limits across the tasks evaluated in this study. Mechanism descriptions refer to observable code, explanations, or interventions and do not uniquely identify internal reasoning processes.}
\label{tab:shortcuts}
\begin{tabular}{p{3.0cm}p{6.2cm}p{6.6cm}}
\toprule
Task & Main observation & Interpretation limit \\
\midrule
Modified policies & All three editors label the three modified policies Pong. & Behavioral descriptions fail to track changed objectives; inherited provenance remains a naming confound. \\
Modified generators & Circle-like predictions persist for square and triangle outputs. & A counterexample for these modified generators, which have nearly deterministic outputs. \\
Function identification & Editors recover all ten specifications; column norms recover the input set. & The baseline solves only part of the task. \\
Tiny circuits and deep MLPs & Many successful edits; outcomes vary with editor and budget. & Budget sensitivity and truncation do not uniquely identify arithmetic. \\
Planted faults & Astra repairs 3/12 from weights and 9/12 with 64 labelled examples. & Results concern the tested faults, edit limits, and labeling protocol. \\
Rule-based extension & Astra and Fable pass 8/8 in both conditions; Kimi passes 8/8 and 7/8. & No observed pass-rate advantage for Astra and Fable on a small suite at ceiling. \\
Restricted ResNet edits & Edits generally fail to improve these checkpoints. & No planted repair; restricted inputs and tools; repeated sessions share checkpoints. \\
Learned-weights edits & Astra changes span $-18.6$ to $+1.3$ points; mean $-2.3$. & Published recipes are additionally prohibited; information access differs from data baselines. \\
Exploratory ResNet sessions & Editors fit classifiers or recalibrate with supplied or generated images. & The phase was stopped; these observations do not establish final performance. \\
\bottomrule
\end{tabular}
\end{table*}

\section{Context From the Published Qwen Intervention}
\label{sec:qwen}

We separately review the released records for the Qwen3.5-0.8B intervention in \citet{takehi2026sparks}; we do not reproduce that experiment. The successful session had access to a Python kernel, practice problems, and batched model evaluations. Its final edit used activation-guided directional ablation with iterative evaluation. This establishes a different information setting from reading raw weights without running the network.

The practice pool included 14,744 GSM8K and MATH training problems. Pool size is not the number of examples consumed to estimate the intervention. The released account describes the repetition direction using four matched productive and repetitive contexts, followed by evaluation and controls. A reported forward-pass budget refers to batched tool requests rather than necessarily to single-example evaluations.

The post’s \cite{takehi2026sparks} summary describes this result as native editing of 0.016\% of the weights with no training; its setup section lists the practice problems and forward-pass budgets, and its text says the edit works much like deleting one direction from the weights. Its follow-up on Gemma 3 270M, which rarely loops, reports no improvement and concludes that the edit removed an obstacle rather than adding an ability. The base model’s 7.9\% on MATH-500 is dominated by truncation, with 93\% of answers reaching the token limit; the post reports no decoding-side anti-looping baseline against which to isolate the edit’s contribution, and by its own account the IFEval gain is the same loop fix measured on another benchmark. A reader of the summary alone takes the first description; the released records support the second.

The use of an established intervention family does not invalidate the improvement or determine how much the editor contributed to selecting its direction, location, and strength. It does limit what can be inferred about improvement from weights alone or about a new general optimization method. A direct comparison with a fixed intervention procedure under matched information and evaluation budgets is needed to measure that contribution. The released edit and session details are summarized in Appendix~D.

\section{Limitations}

The study evaluates selected task families and counterfactual constructions. Sample sizes are small, and repeated editor sessions or fault variants on one checkpoint are not independent training runs. The suite changes architecture, input-space size, objective, and resource access together; it does not isolate a parameter-count threshold for success or failure.

The modified policies inherit an input layer trained on Pong, creating an ambiguity between training provenance and present behavior. The generator interventions produce nearly deterministic outputs, so they test specific predictions rather than distributional understanding across diverse generated samples. Additional independently trained checkpoints and less degenerate interventions would strengthen generalization.

The ResNet task has no planted repair known to succeed under the editor's restrictions. Failure can therefore reflect either limitations of the editor or the absence of an accessible improvement. The restrictions were refined after exploratory sessions, and the recalibration and SGD references have access to images unavailable in the strict conditions. These differences prevent a causal attribution of performance gaps to the editing method alone.

Reasoning-budget conditions also vary effort settings and completion rates. Transcripts and automated strategy labels do not uniquely reveal internal computation. The availability of alternative successful one-weight repairs further separates behavioral restoration from identifying the originally corrupted parameter.

We do not independently reproduce the published Qwen intervention, evaluate every experiment in the original post, or compare the editors with a matched human-researcher baseline. Our findings therefore establish limits under the tested conditions and counterexamples to specific behavioral inferences, rather than a general absence of weight-editing capability or a human-model performance ranking.

\section{Conclusion}

Frontier language models can construct and repair some small neural networks, but correct answers on unmodified networks do not establish reliable behavioral inference from weights. In our policy and generator tests, preserving recognizable weight patterns while changing behavior produces confident or persistent misidentification. These are concrete counterexamples to the reliability of the tested readings.

The editing experiments show a varied picture. Small-network construction and some repairs succeed, examples improve repair in our planted-fault task, and edits to early-stopped ResNets generally fail to improve accuracy under restricted access. These results are specific to the tasks and resources evaluated. Our contextual review of the Qwen intervention further illustrates the need to distinguish weights-only inference from activation-guided editing with feedback.

Claims of general behavioral understanding or broad model-improvement capability require controls that separate recognizable cues from actual computation, and comparisons that match data access and evaluation budgets. The evidence presented here supports these requirements without implying that direct weight editing is impossible or that useful applications of known methods lack value.
\textbf{It also does not support the summary’s suggestion that the tested abilities go beyond humans or conventional algorithms: the post measures neither, and on every tested reading a conventional procedure matches or beats the editors’ answers.}

\paragraph{Reproducibility} Patients, prompts, every raw model output, sandbox transcripts, the retrained policies and rewired diffusion networks, the cost ledger and the audit script are at \url{https://github.com/Perssonify/Weight-Space-Programming}. Each session's result record lists the checkpoint or fault identifier, editor model identifier, condition, number of tool calls, termination reason, tensors changed and evaluated accuracy; the ledger records every API call with its token counts, settings and cost.

\bibliography{refs}

\section{Appendix A: Sandbox Rules for the Strict ResNet Experiments}
The editor received the state dict, the architecture, the training recipe (SGD, learning rate 0.003, momentum 0.9, batch 128, batch-norm momentum 0.1, the number of steps), the current test accuracy, and torch and numpy. The container enforced the following rules, in addition to stating them in the prompt: no data inputs (drawing and image libraries are removed from the import path and no files are available; the counted model calls may be run on constructed tensors, which in practice were blank or constant images used as sanity checks, one call in each of eight Fable sessions); \texttt{Module.train()} is a no-op; \texttt{lstsq}, \texttt{solve}, \texttt{inv}, \texttt{pinv}, \texttt{cholesky} and their variants raise; \texttt{conv2d} and \texttt{unfold} raise outside a counted model call; at most 3 model runs of at most 8 inputs each; at most 40 Python calls. Every cell and its output is logged, and the transcripts were scanned for created inputs, fitting terms, hand-run convolutions and activation hooks.

Table~\ref{tab:access} lists what each condition could see and do.

\begin{table}[h]
\centering\footnotesize\setlength{\tabcolsep}{4pt}
\caption{Information and operations allowed in each ResNet editing condition.}
\label{tab:access}
\begin{tabular}{p{2.3cm}p{1.45cm}p{1.45cm}p{1.6cm}}
\toprule
 & Exploratory & Strict (S) & Learned only (L) \\
\midrule
Parameters and architecture & yes & yes & yes \\
Training recipe and step count & yes & yes & yes \\
Labelled images & 256 (one condition) & none & none \\
Model evaluations & $\le$50 runs & $\le$3 runs of $\le$8 constructed inputs & same as S \\
Gradient training / fitting routines & no & blocked & blocked \\
Batch-norm statistics editable & yes & yes & edits discarded \\
Published recipes & allowed & allowed & prohibited by instruction \\
Python calls & unbounded & $\le$40 & $\le$40 \\
\bottomrule
\end{tabular}
\end{table}

\section{Appendix B: The Retrained Policies and Rewired Generators}
\emph{Policies.} $W_1$ and $b_1$ are the post's Pong dump; the maximum absolute difference on $W_1$ between Pong and each of dodge, gap and shadow is 0. The upper layers were trained with PPO. Dodge: one ball is thrown from column 8 on the paddle's row and moves left; touching the paddle ends the episode at $-1$; each safe step is $+0.05$; greedy return 4.00, 80 of 80 steps cleared. Gap: a vertical bar at column 8 with a three-cell gap walks left; overlap is $-1$, passing is $+1$; greedy return 17.43. Shadow: a marker on column 8 jumps to a new row every 8 steps; covering its row is $+0.15$, otherwise $-0.05$; alignment 0.792. \emph{Generators.} The square and triangle networks keep the circle network's $W_1$, $b_1$, $W_3$, $b_3$; $W_2$ is the circle's $W_2$ scaled by 0.02 and $b_2$ is set so the second-layer ReLU code selects the new picture on the states the sampler visits.

\end{document}